\documentclass{ecai} 

\usepackage{latexsym}
\usepackage{amssymb}
\usepackage{amsmath}
\usepackage{amsthm}
\usepackage{booktabs}
\usepackage{enumitem}
\usepackage{graphicx}
\usepackage{subcaption}
\usepackage{color}
\usepackage{subcaption}
\usepackage{makecell}
\usepackage{balance}
\usepackage{float}
\usepackage{lastpage}
\usepackage{color, colortbl}
\usepackage{tikz}
\usetikzlibrary{arrows.meta, positioning, calc}

\usepackage{fancyhdr}
\usepackage[skip=0.5em]{parskip}

\newcommand{\BibTeX}{B\kern-.05em{\sc i\kern-.025em b}\kern-.08em\TeX}

\begin{document}


\begin{frontmatter}

\title{Can Ocean Dynamics Unlock Near Real-Time Underwater Acoustic Communications?}

\author{\fnms{Paulo~E.}~\snm{Santos}}
\author{\fnms{Zachary}~\snm{Cooper-Baldock}}
\author{\fnms{Nabil}~\snm{Humphrey}} 

\address{\{paulo.santos, zachary.cooperbaldock, nabil.humphrey\}@priorianalytica.com\\ PrioriAnalytica Pty Ltd\\ L6, 74 Pirie Str., Adelaide,\\ SA 5000, Australia}

\begin{abstract}
Underwater acoustic communication (UWAC) fails most often not in the modem but in the medium. Links are planned blind to the dynamic ocean structure that governs acoustic propagation. We argue that reliable communications in littoral waters demands a shift from reactive channel estimation to channel planning according to environmental predictions---inferring the channel from the physical state of the ocean before transmission. We present TIDE ACOMMs (Turbulence Inference with Data-driven Engine for Acoustic Communications), a machine learning framework in which a conditional generative architecture is used to map sparse, noisy observations to physically consistent three-dimensional fields of temperature, salinity, currents, and sound-speed structure in the surrounding waters. We claim that this information can be used to optimise UWAC. Preliminary internal benchmarks indicate that this method achieves high-resolution ($>128^3$) volumetric reconstruction at 35\,Hz inference within a $\sim$6\,GB memory footprint. This is fast and light enough for deployed, edge-based decision loops. Coupled to a decision layer that optimises modulation, coding, frequency, depth, timing, and routing under calibrated uncertainty, this transforms UWAC from a reactive vulnerability into an environmentally adaptive capability, with long-term implications for maritime autonomy, seabed infrastructure, and undersea defensive advantages.
\end{abstract}

\end{frontmatter}

\thispagestyle{fancy}
\section{Introduction}

Reliable underwater acoustic communication (UWAC) is the connective system of modern maritime operations. It links submarines, autonomous underwater vehicles (AUVs), seabed sensor networks, and offshore infrastructure into a coherent operational picture~\cite{akyildiz2005, stojanovic2009}. In defence and security contexts, even brief communication failures can cascade into catastrophic outcomes: loss of control of unmanned assets, delayed threat detection, or compromised situational awareness across a distributed fleet. As operational autonomy expands, with AUV swarms and long-endurance assets increasingly central to maritime defence, and as strategic programmes such as the AUKUS pact, offshore energy expansion, and climate-critical ocean observation all depend on resilient subsea connectivity, the tolerance for brittle communication links is converging to null.

UWAC performance is persistently degraded by the complex and dynamic nature of the ocean itself. Turbulence, internal waves, fronts, eddies, and thermohaline gradients distort acoustic signals, refract propagation paths, and create channel environments that evolve on timescales far shorter than conventional planning cycles~\cite{apel2007, stojanovic2009}. The ocean's three-dimensional structure of temperature, salinity, and currents changes on space and time scales that routinely break today's planning tools. The result is conservative operating margins, brittle links, and lost opportunity for data persistence. Our position is that this is not fundamentally a signal-processing problem but an environmental-intelligence problem. Communications systems fail because they are blind to the fluid medium through which they transmit. We call this the Environmental Modelling Bottleneck.

Our position can be stated in four claims. \emph{First, predict before transmitting:} the dominant paradigm estimates the channel reactively, from pilot signals and past packet outcomes, after the environment has already degraded the link. Predicting the channel from the physical state of the ocean allows transmission decisions to be made before a signal is committed to the water. \emph{Second, only learned surrogates can close the loop:} models trained on physics-based and observational data are currently the only class of environmental model fast enough for in-mission decision timescales while remaining physically credible. \emph{Third, uncertainty is part of the product:} a calibrated distribution over ocean states, propagated into a distribution over channel conditions, enables robust rather than merely optimistic communication plans. \emph{Fourth, littoral waters must come first:} the most difficult environment to predict is also the most operationally consequential, and system design should be driven by it. The remainder of this position paper develops these claims and the framework we are building around them.

\section{Why the Ocean Is the Channel}
\label{sec:physics}

\begin{figure}[H]
\centering
\begin{tikzpicture}[font=\scriptsize, x=1mm, y=1mm]
\begin{scope}
  \draw[-{Stealth[length=1.5mm]}] (0,2) -- (17,2) node[below=1mm, pos=0.55] {$c(z)$};
  \draw[-{Stealth[length=1.5mm]}] (0,2) -- (0,-33) node[rotate=90, above=1mm, pos=0.5] {depth $z$};
  \draw[very thick, blue!65!black]
    (11,0) .. controls (12,-4) and (12.5,-6) .. (12.5,-8)
    .. controls (12.5,-13) and (5,-14) .. (4.2,-20)
    .. controls (3.6,-26) and (5.5,-30) .. (6.5,-33);
  \draw[gray, dashed] (0,-8) -- (12.5,-8);
  \node[right, gray, align=left] at (5.5,-5) {mixed\\ layer};
  \node[right, blue!65!black, align=left] at (8,-17) {thermo-\\ cline};
  \node[below] at (8.5,-33) {(a)};
\end{scope}
\begin{scope}[xshift=26mm]
  \fill[gray!18] (28,-0.4) -- (56,-0.4) -- (56,-11) -- (36,-3) -- cycle;
  \node[gray!50!black] at (46,-4.5) {shadow zone};
  \draw[cyan!60!blue, thick] (0,0) -- (56,0) node[above left=0mm and 2mm] {sea surface};
  \fill[brown!35] (0,-30) rectangle (56,-33.5);
  \draw[brown!55!black, thick] (0,-30) -- (56,-30);
  \node[brown!45!black] at (48,-32) {seabed};
  \node[circle, fill=black, inner sep=1.2pt, label={[font=\scriptsize]above left:{src}}] (s) at (3,-9) {};
  \node[fill=black, inner sep=1.4pt, label={[font=\scriptsize]right:{rx}}] (r) at (50,-17) {};
  \draw[red!70!black] (3,-9) .. controls (7,-5) and (11,-2) .. (15,0);
  \draw[red!70!black] (15,0) .. controls (24,-5) and (38,-11) .. (50,-17);
  \draw[red!70!black] (3,-9) .. controls (10,-16) and (16,-24) .. (21,-30);
  \draw[red!70!black] (21,-30) .. controls (31,-22) and (41,-18) .. (50,-17);
  \draw[red!50, densely dotted, thick] (3,-9) .. controls (6,-19) .. (9,-30)
    .. controls (15,-16) and (19,-8) .. (24,0)
    .. controls (32,-9) and (42,-14) .. (50,-17);
  \node[below] at (28,-33) {(b)};
\end{scope}
\end{tikzpicture}
\caption{Notional littoral acoustic environment. (a)~The vertical sound-speed profile $c(z)$ is set by temperature and salinity structure \cite{speed_of_sound_1, speed_of_sound_2}. (b)~Acoustic energy refracts toward lower sound speed, producing ducting, shadow zones, and dense surface--seabed multipath: several ray paths of different length connect source to receiver, while parts of the water column receive almost nothing. Small changes in the profile reshape all three.}
\label{fig:physics}
\vspace{4ex}
\end{figure}
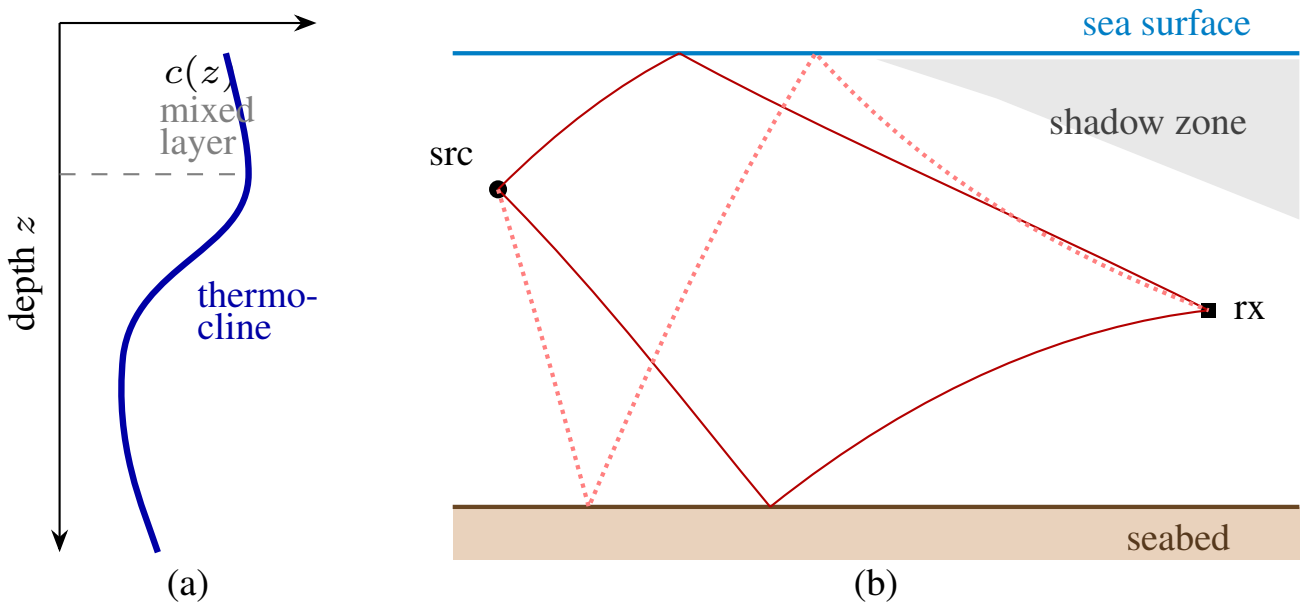

Underwater, the speed of sound is set by temperature, salinity, and pressure; to leading order, \[c \approx 1449.2 + 4.6T - 0.055T^{2} + 1.34(S-35) + 0.016z,\] with $T$ in $^\circ$C, salinity $S$ in psu, and depth $z$ in metres~\cite{jensen2011, medwin1998}. Temperature dominates: a change of a few degrees across a thermocline shifts sound speed by around ten metres per second, and because acoustic energy refracts toward regions of lower sound speed, the vertical structure of temperature and salinity dictates the entire geometry of propagation (Figure~\ref{fig:physics}). A warm mixed layer can trap energy in a surface duct; a sharp thermocline bends energy downward, carving out shadow zones in which received signal level collapses by tens of decibels; deeper gradients steer energy back up into convergence zones. None of this is exotic. It is the operating reality of every sonar and modem in the water column.

In littoral water depths these mechanisms compound. Refracted paths interact repeatedly with the sea surface and the seabed, so a single transmitted symbol arrives many times over: delay spreads of tens of milliseconds smear symbols into one another, bounding usable data rates. The moving sea surface and sheared currents impose time-varying Doppler on each path independently, and seabed type governs how much energy each bottom interaction returns. Every one of these impairments is a function of the environment. In shallow water changes occur with the tide, the season, the wind, and the passage of every internal wave~\cite{apel2007}.

The underwater channel is not random. Conditioned on the ocean state, it is largely computable given a sound-speed field and boundary conditions, established ray and normal-mode models map environment to impulse response and channel statistics with accuracy that operators already trust~\cite{jensen2011}. Reactive link adaptation treats environmentally induced structure as noise to be tracked after the fact; prediction treats it as information to be exploited in advance. What stands between current practice and predictive communications is therefore not acoustics. It is timely, high-resolution knowledge of the ocean state itself. This ``environmental bottleneck'' is explored in the next section.

\section{The Environmental Modelling Bottleneck}

Stakeholders today face an unsatisfactory choice between two classes of tools for modelling complex ocean dynamics. The first class comprises full-physics numerical ocean models such as NEMO~\cite{madec2023}, ROMS~\cite{shchepetkin2005}, HYCOM~\cite{chassignet2007}, and comparable commercial packages. These offer excellent physical grounding but require hours to days of intensive computing time. They are costly to run and maintain, unsuitable for high-resolution real-time nowcasts at the edge, and have limited operational coupling to UWAC decision-making without large, compute-intensive frameworks. At the other extreme, statistical climatologies and simplified acoustic planners are fast but crude: they perform poorly in dynamic shelf regions, coastal environments, and transient events such as frontogenesis, internal tides, and storm passages, and they offer no uncertainty awareness, producing conservative or brittle communication plans.

Emerging physics-informed machine learning surrogates show promise~\cite{fukami2019, kochkov2021, raissi2019}, but existing prototypes typically remain constrained to two-dimensional outputs, low-resolution grids, or high-latency inference. They frequently lack true hierarchical 3D scaling, physically meaningful gradient and energy constraints, rigorous verification against acoustic performance metrics, and integration with planning, control, and communications tooling. Many remain academic exercises without pathways to operational use, particularly in defence environments. Neither slow-but-accurate nor fast-but-crude approaches are fit for time-critical missions in littoral zones, shelf breaks, or other regions of practical oceanographic complexity. Table~\ref{tab:gap} summarises the resulting gap: a fast, physically credible, decision-oriented ocean prediction capability that can drive communications in real time.

\begin{table}[t]
\caption{The tooling gap for communications-grade ocean prediction. The right-hand column states the design target of this work; headline early results are reported in Section~\ref{sec:framework}.}
\label{tab:gap}
\centering
\scriptsize
\begin{tabular}{@{}lccc@{}}
\toprule \toprule
Feature & \makecell{Full-physics\\models} & \makecell{Climatology \&\\planners} & \makecell{TIDE ACOMMs\\(target)} \\
\toprule \toprule
Latency & Hours--days & Seconds & Milliseconds \\ 
Resolution & km-scale grids & Coarse statistics & m to tens of m \\
Physical grounding & Excellent & Weak & Physics-informed \\
Tracks dynamic events & Yes, slowly & No & Yes, real time \\
Uncertainty estimates & Costly ensembles & None & Native, calibrated \\
Edge deployable & No (HPC) & Yes & Yes (GPU/edge) \\
Acoustic coupling & Indirect & Crude & Native outputs \\
\bottomrule
\end{tabular}
\vspace{2ex}
\end{table}

These shortcomings converge most sharply in littoral waters, where the dynamics described in Section~\ref{sec:physics} are more pronounced: strong tidal forcing, seasonal stratification that builds and collapses across the year, estuarine outflows that carve sharp salinity fronts, and bathymetric and sediment variation that dominates boundary interaction drive the channel through its full dynamic range in hours rather than days~\cite{apel2007, stojanovic2009}. Yet these are precisely the waters in which modern undersea operations concentrate: uncrewed vehicle deployment and recovery, mine countermeasures, protection of seabed cables and pipelines, and surveillance of contested chokepoints. The hardest environment to predict is therefore the one in which prediction is most valuable, and it is the littoral case against which environmental intelligence for communications must be designed and evaluated.

\section{The TIDE ACOMMs Framework}
\label{sec:framework}

We propose TIDE ACOMMs (Turbulence Inference with Data-driven Engine for Acoustic Communications), a machine learning framework that leverages conditional generative adversarial networks (cGANs)~\cite{goodfellow2014,mirza2014} to predict high-fidelity, three-dimensional ocean dynamics in real time. Building on our Machine Learning--Accelerated Fluid Dynamics system \cite{cooperbaldock2024, WakePlanner, WakePlanner3D}, and on the broader demonstration that learned surrogates can stand in for the most expensive components of fluid simulation~\cite{WakePlanner3D, kochkov2021}, TIDE ACOMMs replaces the slowest components of the environmental prediction pipeline with fast, data-driven surrogate models, delivering actionable environmental intelligence directly into communication protocols. The objective is to convert environmental intelligence from a slow, model-centric pipeline into a fast, decision-centric loop: near-instant 4D estimation $(x, y, z, t)$ of temperature, salinity, currents, pressure, and derived sound-speed structure at metre to tens-of-metres resolution, on deployable hardware.

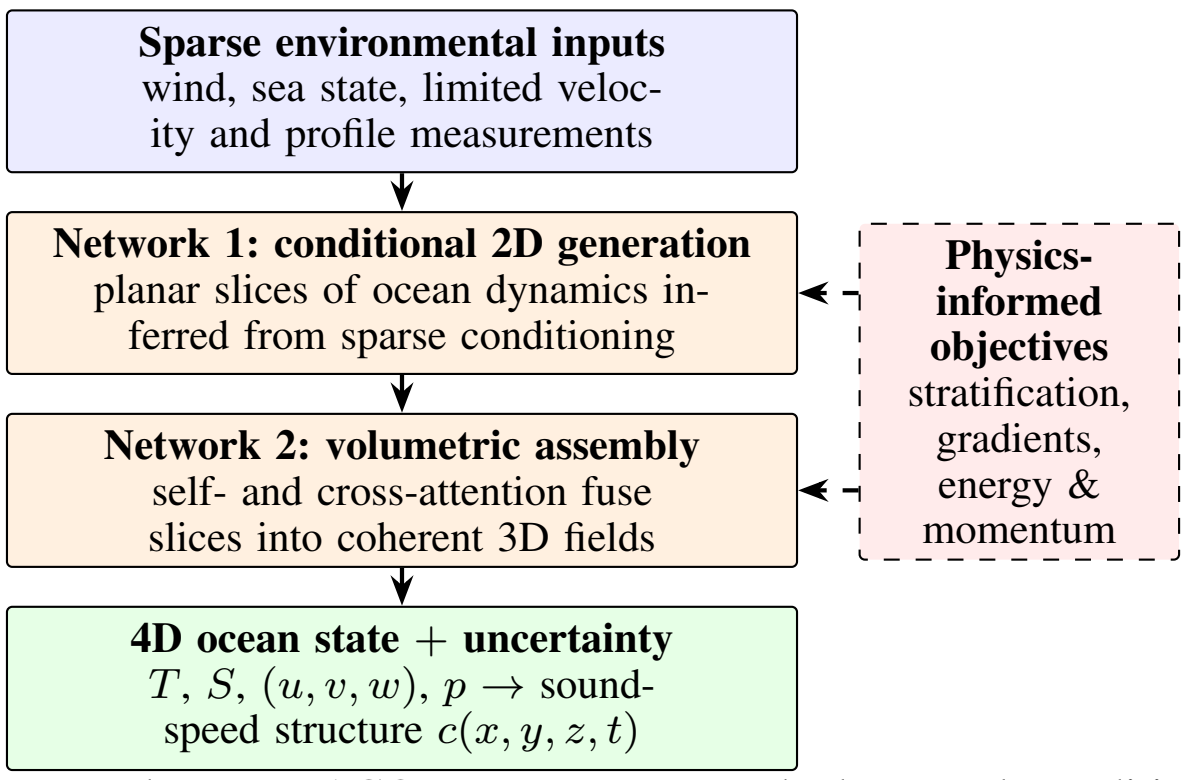
\begin{figure}[t]
\centering
\begin{tikzpicture}[
  font=\footnotesize,
  node distance=2.5mm and 3mm,
  box/.style={draw, rounded corners=1pt, align=center, inner sep=3pt},
  arr/.style={-{Stealth[length=2mm]}, thick}
]
\node[box, fill=blue!8, text width=0.58\linewidth] (in) {\textbf{Sparse environmental inputs}\\ wind, sea state, limited velocity and profile measurements};
\node[box, fill=orange!12, text width=0.58\linewidth, below=of in] (g1) {\textbf{Network 1: conditional 2D generation}\\ planar slices of ocean dynamics inferred from sparse conditioning};
\node[box, fill=orange!12, text width=0.58\linewidth, below=of g1] (g2) {\textbf{Network 2: volumetric assembly}\\ self- and cross-attention fuse slices into coherent 3D fields};
\node[box, fill=green!10, text width=0.58\linewidth, below=of g2] (out) {\textbf{4D ocean state $+$ uncertainty}\\ $T$, $S$, $(u,v,w)$, $p$ $\rightarrow$ sound-speed structure $c(x,y,z,t)$};
\node[box, fill=red!8, dashed, text width=0.22\linewidth, right=4mm of $(g1.east)!0.5!(g2.east)$] (phys) {\textbf{Physics-informed objectives}\\ stratification, gradients, energy \& momentum};
\draw[arr] (in) -- (g1);
\draw[arr] (g1) -- (g2);
\draw[arr] (g2) -- (out);
\draw[arr, dashed] (phys.west |- g1.east) -- (g1.east);
\draw[arr, dashed] (phys.west |- g2.east) -- (g2.east);
\end{tikzpicture}
\caption{The TIDE ACOMMs surrogate: a dual-network conditional generative architecture maps sparse observations to volumetric ocean fields, with physics-informed training objectives keeping generated fields dynamically credible.}
\label{fig:arch}
\vspace{4ex}
\end{figure}

The methodology centres on a dual-network cGAN architecture (Figure~\ref{fig:arch}) trained on high-fidelity oceanographic data, computational fluid dynamics (CFD) analyses, and observational data drawn from diverse sources including satellite products, gliders, moorings, and hindcasts \cite{WakePlanner, WakePlanner3D, cooperbaldock2026wakeset}. The first network generates 2D planar slices of ocean dynamics from sparse environmental inputs: wind, sea state, and limited velocity measurements. The second network assembles these slices into volumetric 3D domains of pressure, salinity, and velocity $(u, v, w)$, enhanced by self-attention and cross-attention mechanisms~\cite{zhang2019} that maintain spatial coherence and physical accuracy across the reconstructed volume. This hierarchical decomposition is what makes large domains tractable at operational resolutions: early results demonstrate high-resolution ($>128^3$) reconstructions at inference rates of 35\,kHz with memory footprints of approximately 6\,GB---smaller and faster than state-of-the-art generative~\cite{oommen2026learning} and diffusion-based~\cite{ho2020} alternatives, and compatible with GPU and edge-class devices for on-platform deployment.

Critically, the surrogate is physics-aware rather than merely data-driven. Training incorporates physics-informed objectives and stability constraints in the spirit of physics-informed learning~\cite{cooperbaldock2024, raissi2019} through stratification-consistent gradients, sound-speed-profile curvature, and energy and momentum considerations. This ensures that generated fields are credible in a physical sense, not just accurate in a statistical one. This guards against the well-known failure modes of purely data-driven systems in under-sampled or out-of-distribution regimes, precisely the strong internal waves, fronts, and storm passages where communications planning matters most. The central research question the framework addresses is whether sparse, noisy environmental inputs can be mapped to reliable 3D ocean states quickly enough to enhance communications. Our position, supported by early results, is that they can.

\section{From Prediction to Decision: Environmentally Aware Communications}

\begin{figure}[t]
\centering
\begin{tikzpicture}[
  font=\footnotesize,
  node distance=2.5mm and 3mm,
  box/.style={draw, rounded corners=1pt, align=center, inner sep=3pt, text width=0.62\linewidth},
  arr/.style={-{Stealth[length=2mm]}, thick}
]
\node[box, fill=blue!8] (s) {\textbf{Sparse sensing}\\ in-situ platforms, surface observations, remote products};
\node[box, fill=orange!12, below=of s] (t) {\textbf{Environmental surrogate}\\ ensemble of 3D ocean states with calibrated uncertainty};
\node[box, fill=orange!12, below=of t] (c) {\textbf{Channel prediction}\\ propagation modelling $\rightarrow$ distributions over loss, delay and Doppler spread, coherence};
\node[box, fill=green!10, below=of c] (d) {\textbf{Decision layer}\\ modulation \& coding, frequency, power, depth, timing, routing};
\node[box, fill=green!10, below=of d] (l) {\textbf{Adaptive transmission}};
\draw[arr] (s) -- (t);
\draw[arr] (t) -- (c);
\draw[arr] (c) -- (d);
\draw[arr] (d) -- (l);
\draw[arr, dashed] (l.east) -- ++(5mm,0) |- (t.east) node[pos=0.25, rotate=90, above, align=center] {measured link performance};
\end{tikzpicture}
\caption{Concept of employment: a decision-centric loop from sparse sensing to adaptive transmission. Every transmission is also a measurement of the channel; feeding link outcomes back into the environmental estimate points toward self-calibrating acoustic networks (Section~\ref{sec:capability}).}
\label{fig:conops}
\vspace{4ex}
\end{figure}
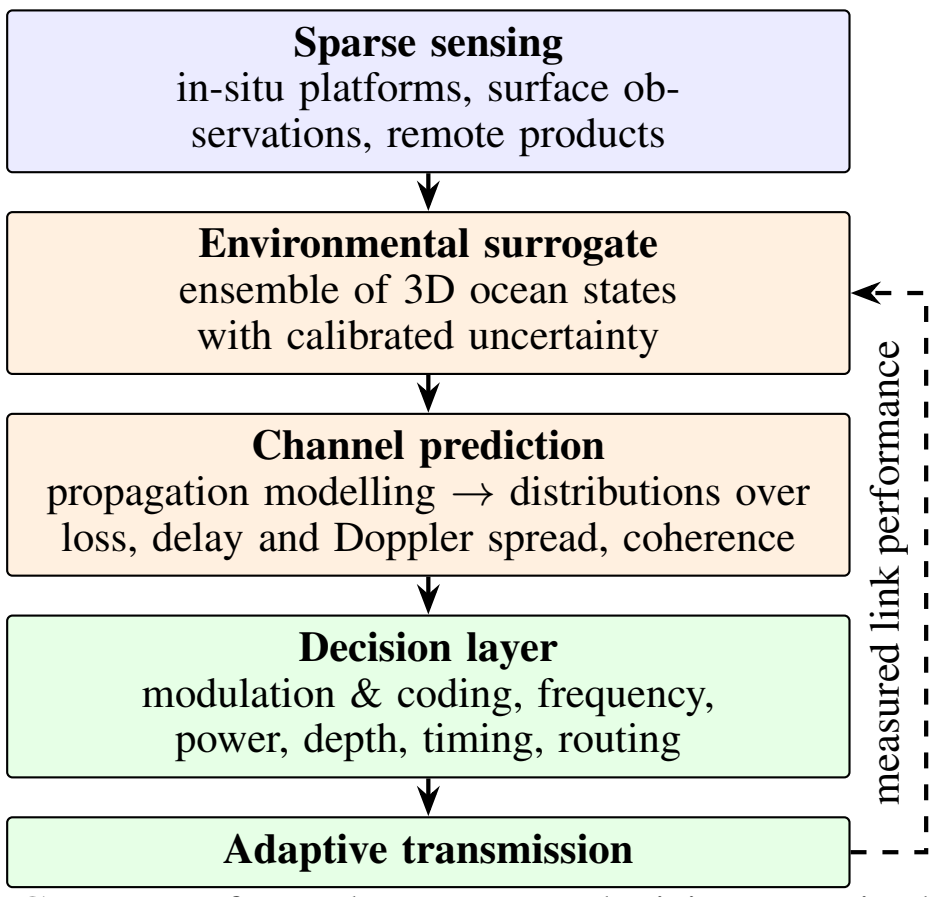

Rapid volumetric prediction is necessary but not sufficient; the value of each prediction is realised only when it changes a communications decision. End users do not need the full state of the ocean everywhere and always: they need the subset of physically correct information that materially alters link planning. TIDE ACOMMs is therefore designed mission-first: it natively outputs the variables that acoustic ray and path models require (sound-speed fields, currents, thermohaline gradients) together with calibrated confidence bounds, rather than generic forecast fields. Figure~\ref{fig:conops} sketches the resulting decision loop.

By rapidly approximating turbulence and thermohaline structure, the framework enables real-time optimisation of acoustic signal parameters: adaptive modulation and coding (AMC)~\cite{wan2015}, frequency selection, transmission depth and timing, route selection, and even dynamic sensor node placement. Coupled with reinforcement-learning-based link planning~\cite{COOPERBALDOCK2026105018, wang2018}, the system can select frequencies, modulations, and routes that maximise throughput and reliability as conditions shift, with adaptive re-planning as the surrogate ingests new inputs. Decision-oriented metrics---bit error rate, throughput, link margin---drive the optimisation, and uncertainty estimates allow the decision layer to apply appropriate margins, falling back to conservative plans when confidence is low.

Crucially, the reasoning is distribution-first. An ensemble of plausible ocean states is propagated into a distribution over channel conditions (transmission loss, delay and Doppler spread, coherence time) and transmission parameters are selected to perform well across that distribution, rather than optimally under a single best-guess field that the ocean may already have invalidated. The same machinery serves covertness: where the environment permits, the system can select the lowest source level and the propagation paths that still achieve the required link margin, reducing counter-detection risk instead of defaulting to maximum power. Predicted link quality supplies edge weights across an entire acoustic network, informing routing, scheduling, and relay selection so that distributed sensor webs and vehicle groups adapt as a system rather than as isolated pairs. Embedding environmental intelligence in this way transforms UWAC from reactive to environmentally aware: autonomous systems and distributed sensor webs can effectively ``sense'' their fluid surroundings and adjust communications to maximise clarity, range, and throughput.

\section{Trust, Validation, and Risk Mitigation}

Mission-critical adoption demands evidence, and verification and validation are embedded in the approach rather than appended to it. Validation proceeds along three pathways: retrospective hindcasts against trusted numerical products and observations; controlled stress tests that probe the model with edge-case dynamics and sensor artefacts; and prospective field validation in representative instrumented environments, benchmarked against state-of-the-art path models. Uncertainty is estimated through a combination of ensemble methods, latent perturbation, and calibrated posterior techniques, and is evaluated for both sharpness and reliability. Transparent data lineage, versioned model releases, and standardised benchmarks aligned to acoustic outcomes allow independent scrutiny of every claim.

The principal technical risks (noisy data, sparse sampling, and out-of-distribution conditions) are mitigated by design. Physics-aware augmentation and synthetic training data~\cite{xie2018} diversify the training corpus and enforce physical plausibility where observations are thin; lightweight model variants optimised for edge deployment preserve capability under compute and power constraints; staged capability releases with strong baselines and graceful degradation paths ensure that when uncertainty is high, the system defaults to conservative plans rather than confident errors. A human-in-the-loop is retained for mission-critical decisions until performance is proven in the field. Responsible operation is itself part of trust: because source level, duty cycle, and timing are decision variables, environmental constraints such as marine-life protection thresholds can be enforced directly in the decision layer, making ecological compliance a property of the optimisation rather than an afterthought.

Operational deployment imposes constraints of its own. Maritime platforms are bounded in size, weight, power, and cooling, and submerged assets may operate for extended periods without reach-back to shore infrastructure: the surrogate must therefore run onboard, tolerate long intervals between model updates, and monitor its own drift against incoming observations in the meantime. A graceful fallback hierarchy is part of the design, from full surrogate-driven adaptation, to climatological priors, to fixed conservative plans, so that degraded inputs degrade performance rather than safety. Interoperability follows the same philosophy: outputs couple to existing modem stacks and standardised waveforms, including the NATO JANUS interoperability standard~\cite{potter2014}, so that adoption rides on software integration rather than new hardware.

Finally, dependence creates attack surface. Once transmission decisions follow a machine learning model, the model itself becomes a legitimate target: adversarially crafted perturbations~\cite{goodfellow2015explaining}, spoofed or selectively degraded sensor feeds, and deliberately induced out-of-distribution conditions could mislead the surrogate precisely when the stakes are highest. Red-team stress testing must therefore extend beyond natural edge cases to deliberate manipulation. The same physics that constrains training helps here: a spoofed observation that violates stratification or hydrostatic consistency is detectable as unphysical, calibrated out-of-distribution detection triggers the conservative fallback rather than a confident error, and signed, versioned model artefacts make tampering evident. Model weights, training corpora, and validation dossiers are treated as controlled assets under the same posture.

\section{From Concept to Capability}
\label{sec:capability}

No single demonstration turns a research model into an operational capability. A staged development pathway does. The natural progression of this runs from curated and well understood benchmarking, into a validated surrogate with robust uncertainty, and finally to field validation in instrumented waters of progressively increasing complexity. At each stage the success criteria are expressed in communication outcomes (bit error rate, throughput, link margin) rather than generic machine learning metrics. Because the framework couples to existing planning tools and modems at the interface level, each stage of development is separately adoptable throughout the process.

The long-term trajectory extends further. Every acoustic transmission is itself a measurement of the channel: packet outcomes, delay spread, and Doppler residuals carry information about the ocean that produced them. Feeding these residuals back into the surrogate (Figure~\ref{fig:conops}) points toward self-calibrating acoustic networks whose environmental awareness improves with use, reducing dependence on dense, dedicated sensing. The same predictions can serve an entire operating area as a continuously updated environmental twin, so that investment in environmental intelligence compounds across the undersea domain rather than being consumed as an acoustics only functionality.

\section{Strategic Impact and Broader Applications}

The proposed capability is expected to deliver immediate benefits for defence and security through higher-throughput, more covert underwater communications; more robust mission planning under uncertainty; reduced time-to-plan during dynamic events; and greater resilience in contested and denied environments for submarines, unmanned underwater vehicles, mine countermeasures, and seabed networks. For allied navies—and for multinational undertakings such as AUKUS—the approach also offers a strategic advantage. As the capability matures and is adopted more widely, increasing operational use and feedback are expected to drive continual model improvement across a broad range of environments, allowing partners to collectively enhance performance through shared experience.

By replacing compute-intensive modelling pipelines with low-latency inference on deployable hardware, the proposed surrogate is expected to substantially reduce the computational cost and energy requirements of advanced ocean prediction. Because it will interface with existing modems and mission-planning software at the systems level, it will also provide a practical pathway for retrofitting existing acoustic networks, enhancing deployed capability without requiring new hardware.

The underlying architecture is also expected to extend well beyond defence applications. In marine science, it has the potential to enable denser, more adaptive observing systems, allowing autonomous underwater vehicles and moorings to adjust sampling and data transmission in real time, thereby improving scientific return per deployment. In offshore energy and subsea infrastructure, it is expected to reduce operational risk by predicting hazardous oceanographic processes—including internal waves, fronts, and eddies—that degrade communications and navigation. Similar benefits are anticipated for search-and-rescue and environmental response through more reliable communications and faster situational awareness.

More broadly, the proposed architecture represents a reusable environmental intelligence platform. The atmospheric boundary layer presents an analogous estimation problem—a stratified, turbulent fluid that is sparsely observed and whose three-dimensional state must be inferred faster than conventional physics-based models allow. Consequently, the same hierarchical generative framework is expected to be adaptable to applications such as urban dispersion prediction for CBRN response and industrial accident management.

This dual-use pathway is expected to be strategically significant. By broadening the user base beyond the maritime domain, it would strengthen the long-term sustainability of the capability, reduce dependence on any single procurement programme, and allow the validation framework developed for the ocean—including benchmarks, uncertainty calibration, and staged field trials—to be transferred directly to atmospheric applications. The result is a unified environmental intelligence capability whose impact is expected to extend across both defence and civilian domains.

\section{Conclusion}

This position paper has set out our position on the development of future, near-real-time underwater acoustic communications. We have deliberately confined the discussion to rationale, architecture, and operational vision, reporting only headline performance figures: commercial and funding constraints prevent a fuller presentation of current empirical results here, though those results motivate and underpin the case we make. The convergence of three trends---the operational rise of maritime autonomy, the maturation of generative 3D and physics-driven machine learning, and the strategic urgency of resilient subsea connectivity---makes this the moment of maximal utility for environmentally adaptive underwater communications. TIDE ACOMMs occupies the gap that neither full-physics models nor climatological planners can fill: it is fast enough for real-time decision loops, physically consistent enough to be trusted in dynamic regimes, uncertainty-aware enough to support mission-critical margins, and engineered for operational coupling rather than offline analysis. By operationalising the synergy between hydrodynamic prediction and acoustic signal processing, TIDE ACOMMs aims to transform underwater communications from a vulnerability into a resilient, adaptive capability---one whose benefits extend from national defence to ocean science, offshore industry, and public safety.

\bibliography{refs}

\end{document}